\documentclass[letterpaper]{article} 
\usepackage[]{aaai2027}  
\usepackage[hyphens]{url}  
\usepackage{graphicx} 
\usepackage{natbib}  
\usepackage{caption} 
\usepackage{algorithm}
\usepackage{algorithmic}

\usepackage{graphicx}

\usepackage{amsmath}
\usepackage{amssymb}
\usepackage{mathtools}

\usepackage{amsfonts}

\usepackage{amssymb}
\usepackage{array}
\usepackage{subcaption}
\usepackage{caption}
\usepackage{textcomp}
\usepackage{url}
\usepackage{verbatim}
\usepackage{graphicx}
\usepackage[dvipsnames,table]{xcolor}
\usepackage{soul}
\usepackage{enumitem}

\usepackage{fancyhdr}
\usepackage{varwidth}
\usepackage{multirow}
\usepackage{mathtools}

\usepackage{datetime2}
\usepackage{pifont}
\usepackage{tabularx}

\usepackage[accsupp]{axessibility}  

\usepackage{newfloat}
\usepackage{listings}

\usepackage{booktabs}
\usepackage{makecell}

\usepackage{kotex}
\usepackage{soul}

\usepackage[most]{tcolorbox} 

\newcommand{\sys}{\textsf{\small AgentMerge}}

\definecolor{caribbeangreen}{rgb}{0.0, 0.6, 0.6}

\definecolor{asparagus}{rgb}{0.53, 0.66, 0.42}

\definecolor{dg}{rgb}{0.0, 0.65, 0.0}

\newcommand{\remove}[1]{}

\makeatletter
\newcommand\blthanks[1]{%
  \begingroup
  \renewcommand\thefootnote{}\footnote{#1}%
  \addtocounter{footnote}{-1}%
  \endgroup
}
\makeatother

\usepackage{newfloat}
\usepackage{listings}
\DeclareCaptionStyle{ruled}{labelfont=normalfont,labelsep=colon,strut=off} 
\floatstyle{ruled}
\newfloat{listing}{tb}{lst}{}
\floatname{listing}{Listing}

\usepackage{booktabs}

\title{AgentMerge: Topology-Agnostic Role Merging for Token-Efficient LLM-based Multi-Agent Systems}
\author{
    Donghwa Kang\textsuperscript{\rm 1,}\equalcontrib, Mingyu Jun\textsuperscript{\rm 1,\rm 2,}\equalcontrib, Doohyun Kim\textsuperscript{\rm 1}, Hyeongboo Baek\textsuperscript{\rm 3,\textdagger}, Brent~ByungHoon~Kang\textsuperscript{\rm 1,\rm 2,\textdagger}\blthanks{Hyeongboo Baek and Brent ByungHoon Kang are the corresponding authors.}
}
\affiliations{
    \textsuperscript{\rm 1}Korea Advanced Institute of Science and Technology (KAIST) \\
    \textsuperscript{\rm 2}CySecuLab
    \\
    \textsuperscript{\rm 3}University of Seoul

    hbbaek@uos.ac.kr, brentkang@kaist.ac.kr
}

\begin{document}

\maketitle

\begin{abstract}
Large language model (LLM)-based multi-agent systems (MAS) achieve high accuracy by assembling agents with diverse roles, much as humans collaborate.
However, overly fine-grained roles cause agents to behave inefficiently, and token usage grows disproportionately relative to the resulting accuracy gains.
Existing methods optimize a MAS by generating or removing nodes and edges, but they treat each role as an atomic unit and thus cannot consolidate multiple roles into one.
We introduce role merging as a new paradigm for LLM-based MAS optimization, and propose \sys{}, which merges multiple roles into a single composite role to reduce token usage while preserving the functionality of each agent.
\sys{} learns which roles to merge offline in a topology-agnostic manner, and at runtime further merges agent nodes with similar outputs without additional training, exploiting the given topology.
Extensive experiments across six benchmarks with Deepseek-V3 as the backbone LLM show that \sys{} achieves higher average accuracy than state-of-the-art post-pruning methods while using 47.1\%--56.1\% fewer tokens. \sys{} also remains effective across diverse MAS topologies without re-optimization.
\end{abstract}


\section{Introduction}
\label{sec:intro}

Large language model (LLM)-based multi-agent systems (MAS) have demonstrated strong problem-solving capabilities across a wide range of tasks, such as general reasoning~\cite{du2023improving, chan2024chateval, liang2024encouraging}, mathematical reasoning~\cite{li2024more, chen2024reconcile}, and code generation~\cite{qian2024chatdev, ishibashi2024self}.
Prior studies show that, much as humans collaborate through mutual communication, assembling LLM-based agents with distinct roles into a single team achieves higher accuracy than that of a single agent~\cite{li2023camel, chen2024agentverse}.
Recently, efforts have sought to improve accuracy on difficult tasks by refining each agent's role, increasing the number of agents, and thereby constructing complex and diverse communication structures~\cite{qian2025scaling, wang2025mixture, chen2025internet}.
However, even though advances in LLM capability allow a single agent to handle multiple tasks, these increasingly fine-grained roles induce agents to behave in unnecessary or inefficient ways~\cite{wang2024rethinking, cemri2026multi}.
Moreover, as the number of agents grows, redundant and repetitive inter-agent communication causes token usage to increase disproportionately relative to the resulting accuracy gains~\cite{wang2024reasoning, li2024improving}.

\begin{figure}
    \centering
    \includegraphics[width=1\linewidth]{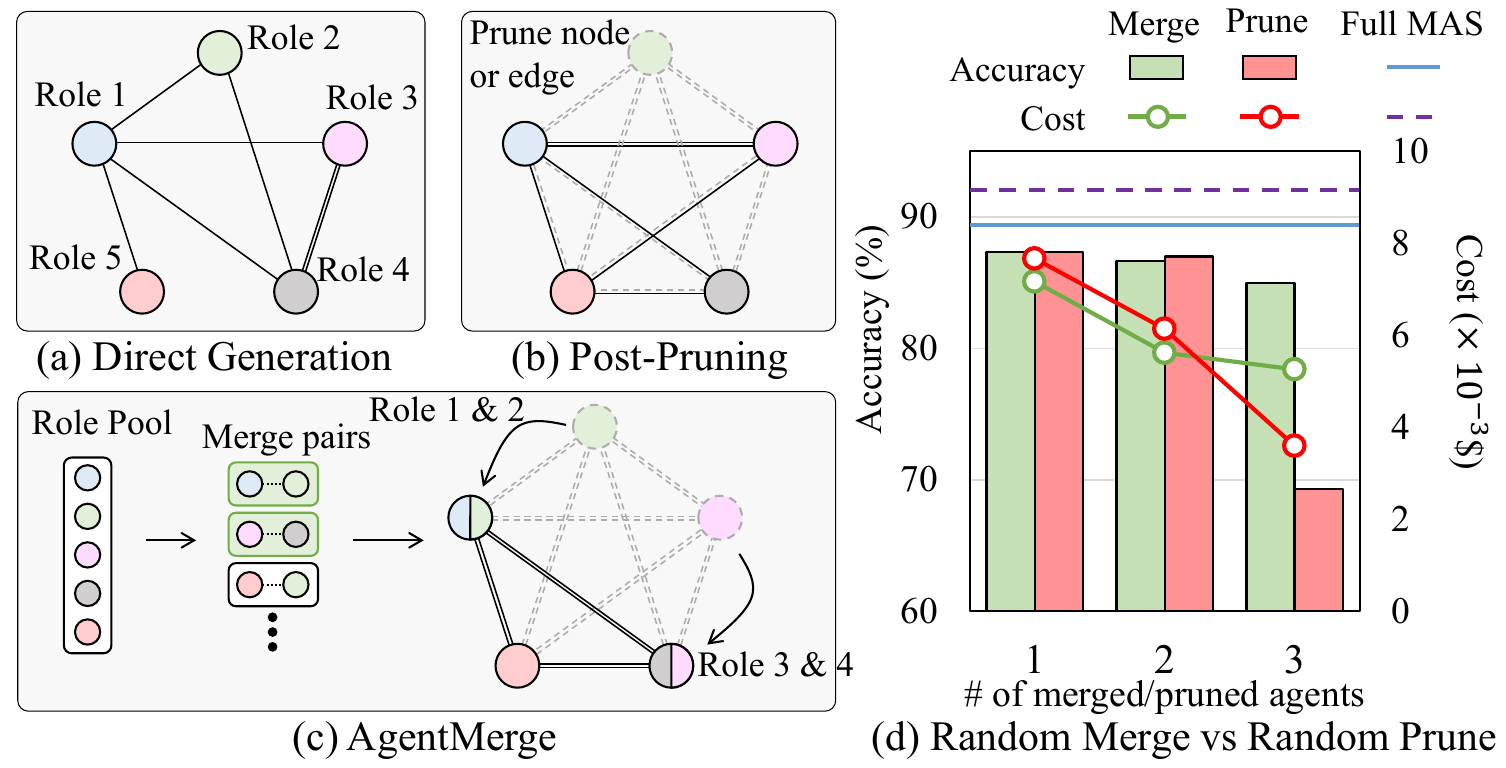}
    \caption{
    Comparison of \sys{} with existing MAS optimization methods.
    (a) Direct generation and (b) post-pruning generate or modify the topology at the level of nodes and edges, whereas (c) \sys{} merges distinct roles into a single composite role.
    (d) Accuracy and cost of the full MAS, random merging, and random pruning.
    }
    \label{fig:intro}
\end{figure}

To reduce such inefficiency, an efficient MAS must satisfy three requirements: (i) \textbf{Accuracy}: achieving high accuracy under topology modification; (ii) \textbf{Efficiency}: minimizing the total token usage of the MAS; and (iii) \textbf{Generality}: generalizing to MAS with diverse topologies.
To partially address these requirements, recent methods directly modify or optimize the MAS topology (i.e., the number of agents and their communication structure).
As shown in Figs.~\ref{fig:intro}(a) and (b), they fall into two categories.
The first is direct generation, which produces an efficient topology conditioned on the task and input.
G-Designer and ARG-Designer~\cite{zhang2025gdesigner, li2026assemble} dynamically adjust edges and nodes to produce diverse topologies according to the input.
The second is post-pruning, which removes redundant edges or unnecessary nodes.
These methods prune edges from a given MAS graph (e.g., AgentPrune~\cite{zhang2025cut}) or remove both nodes and edges (e.g., AgentDropout, SafeSieve~\cite{wang2025agentdropout, zhang2026safesieve}) to reduce redundant communication and unnecessary agent invocations.

However, these methods can only generate or remove agents at the granularity of individual roles, and since optimizing a role for every task is inherently difficult, a suboptimal role leads to inefficient behavior.
Moreover, even when a modern LLM is capable enough to cover several such roles at once, a separate agent must still be invoked for each.
To overcome this limitation, we consider \textit{merging} the system prompts of multiple roles into a single LLM agent.
Fig.~\ref{fig:intro}(d) reports the accuracy on 100 HumanEval samples with Qwen2.5 (32B)~\cite{team2024qwen2}, using a fully connected MAS with four roles (`Algorithm Designer', `Code Implementer', `Programming Expert', `Decision Maker') when 1--3 agents are randomly pruned or merged.
As a minimal instantiation of merging, we simply concatenate the system prompts here.
For stable output formatting, `Decision Maker' is always placed last even when merged.
Retaining all agents (``Full MAS'') attains the highest accuracy but incurs the largest cost, driven by token usage\footnote{We estimate cost based on a commercial cloud platform (https://futureagi.com/llm-cost-calculator/nebius/qwen-qwen2-5-32b-instruct), at \$0.06/1M input tokens and \$0.2/1M output tokens.}.
Randomly merging agents yields only a marginal accuracy drop while steadily lowering cost, whereas pruning tracks merging up to two removed agents but drops sharply in both once only a single agent remains.
This contrast arises because merging preserves the roles of the combined agents by consolidating their system prompts, whereas pruning discards agents whose roles are essential, such as generating code or refining the output format.

This indicates that existing MAS optimization methods face a dilemma: removing an agent that plays an essential role collapses accuracy (violating (i)), whereas retaining it leaves its computational cost intact (violating (ii)).
Merging instead consolidates such roles into a single agent and thus satisfies (i) and (ii) simultaneously. In addition, pruning-based methods must be re-optimized for every MAS topology, and therefore fail to satisfy (iii) generality.

To overcome these limitations, we propose \sys{}, a new role merging method that merges distinct roles in a MAS into a single composite role.
As shown in Fig.~\ref{fig:intro}(c), \sys{} merges only the effective role pairs from a role pool.
Specifically, \sys{} learns topology-agnostic role pairs that, on average, jointly satisfy (i) and (ii) across random MAS topologies, thereby addressing (iii), and further merges agents at runtime based on their output similarity for additional topology-specific savings.
Our experimental results with Deepseek-V3 show that \sys{} satisfies all three requirements while achieving higher accuracy than existing post-pruning methods and using 47.1\%--56.1\% fewer tokens.
We summarize our contributions as follows:
\begin{itemize}
    \item We introduce role merging as a new paradigm for LLM-based MAS optimization, consolidating multiple roles into a single composite role.
    \item We propose \sys{}, a merging method that learns topology-agnostic role-level mergeability and further refines the merge at the node level for a given topology.
    \item Comprehensive experiments across six benchmarks show that \sys{} outperforms existing methods in both accuracy and efficiency, while generalizing to diverse MAS topologies.
\end{itemize}

\section{Related Works}
\label{sec:related}

\subsection{Topology Optimization for MAS}

MAS frameworks such as AutoGen, GPTSwarm, and MetaGPT~\cite{wu2023autogen, zhuge2024gptswarm, hong2024metagpt} enable multiple agents to collaborate, achieving higher accuracy than a single agent.
However, token usage grows rapidly with the number of agents, motivating optimization methods in two categories: (i) direct generation and (ii) post-pruning.
Direct generation methods construct agent nodes and edges according to the task or input query.
DyLAN~\cite{liu2024dynamic} selects a task-oriented agent team through a preliminary trial, AnyMAC~\cite{wang2025anymac} selects the agent and its context at each step, and EvoMAC~\cite{hu2025self} evolves the network through textual backpropagation, while G-Designer~\cite{zhang2025gdesigner} and ARG-Designer~\cite{li2026assemble} generate the topology via a GNN-based autoencoder and autoregressive graph generation, respectively. Based on the similarity of agent outputs, SelfOrg~\cite{tastan2026stochastic} and MAC~\cite{peng2025mac} rewire or mask agents.
Post-pruning methods instead remove redundant nodes and edges from a given topology.
AgentPrune~\cite{zhang2025cut} performs one-shot pruning with a trainable graph mask, AgentDropout~\cite{wang2025agentdropout} optimizes the adjacency matrix of each round so that participating roles vary, and SafeSieve~\cite{zhang2026safesieve} prunes edges via 0-extension clustering guided by accumulated performance feedback.
Both categories, however, operate only at the granularity of individual roles, generating or removing agents without altering the roles themselves.
Consequently, a suboptimal role leads to inefficient behavior and cannot be replaced by a more efficient one, and post-pruning methods must additionally re-optimize whenever the given MAS topology changes, limiting their generality.

\subsection{Prompt Merging and Composition}

Recent studies show that assigning multiple roles to a single agent can improve accuracy or reduce token usage~\cite{schreiber2024toward, li2025chain, pai2026billy}.
SPP~\cite{wang2024unleashing} dynamically identifies task-specific personas and simulates their collaboration through the multi-turn self-collaboration of a single agent, outperforming prior prompting methods.
SPOC~\cite{zhao2025boosting} trains a single LLM to interleave solutions and verifications within a single inference pass through synthetic data and online reinforcement learning, improving mathematical reasoning.
Another line of work~\cite{alfahid2026improving} integrates distinct reasoning roles into a single metacognitive prompt, achieving performance comparable to a multi-agent setting.
However, these studies remain confined to optimization within a single agent, and efficiently assigning multiple roles to each agent in a MAS remains underexplored.
In contrast, \sys{} learns which roles to merge and which to keep separate within a complex MAS, improving accuracy while minimizing token usage across diverse topologies.

\section{AgentMerge: Methodology}
\label{sec:method}

\begin{figure*}
    \centering
    \includegraphics[width=1\linewidth]{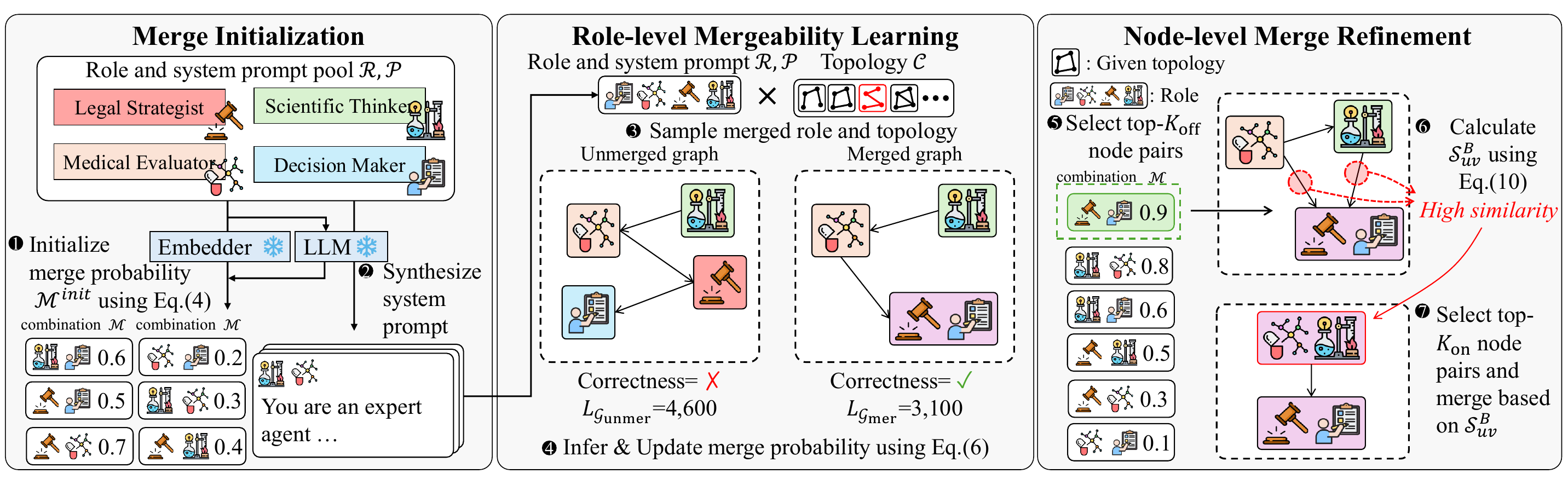}
    \caption{The overall workflow of \sys{}: \ding{182} Initialize merge probability via LLM and embedding model; \ding{183} Synthesize each merged role's system prompt via LLM; \ding{184} Sample merged role and topology; \ding{185} Infer merged graph and unmerged graph separately; \ding{186} Select and merge $K_{\text{off}}$ node pairs based on given topology; \ding{187} Calculate $\mathcal{S}^{B}_{uv}$ using Eq.~\eqref{eq:online_score}; \ding{188} Select and merge $K_{\text{on}}$ node pairs based on $\mathcal{S}^{B}_{uv}$.}
    \label{fig:main_method}
\end{figure*}

In this section, we propose \sys{}, a novel method that merges multiple roles into a single composite role.
As illustrated in Fig.~\ref{fig:main_method}, \sys{} operates in three stages.
First, \sys{} initializes merge probabilities and synthesizes merged system prompts (Sec.~\ref{subsec:init}).
Second, \sys{} refines these probabilities over random topologies to identify effective merging pairs at the role level (Sec.~\ref{subsec:offline}).
Finally, \sys{} further reduces token usage at runtime for specific topologies by combining these probabilities and output similarity, without additional training (Sec.~\ref{subsec:online}).

\subsection{Problem Formulation}
\label{subsec:formulation}

Let $\mathcal{G}$ be the directed communication graph of an LLM-based multi-agent system.
Each node in $\mathcal{G}$ is assigned a role drawn from a predefined role pool $\mathcal{R}=\{r_1, \dots, r_n\}$ along with its corresponding system prompt $\mathcal{P}=\{P_1, \dots, P_n\}$.
Given this role pool, a configuration $c$ sampled from a random topology distribution $\mathcal{C}$ determines the communication structure among the $n$ nodes, each assigned a distinct role from $\mathcal{R}$.

The objective of \sys{} is to find the role-level merge probability matrix $\mathcal{M}$ that maximizes the expected reward on average across $\mathcal{C}$, rather than overfitting to any single topology.
\sys{} performs the merge by combining the system prompts $P_i, P_j$ of two different roles $r_i, r_j$ into a single composite system prompt.
The detailed merge algorithm on the MAS graph, including how merging contracts the graph, is described in Sec. A of the supplementary material.
The merge decision for distinct roles $r_i$ and $r_j$ is governed by a binary merge variable $m_{ij}\sim\text{Bernoulli}(\mathcal{M}_{ij})$, where $\mathcal{M}_{ij}$ denotes the probability of merging the two roles.
We refer to $m = \{m_{ij}\}$ as the merge mask and denote the graph merged according to $m$ under configuration $c$ as $\mathcal{G}_{c,m}$.
Thus, the objective function of \sys{} is formulated as follows:

\begin{equation}
    \operatorname*{\mathrm{argmax}}_{\mathcal{M}}\mathbb{E}_{c\sim \mathcal{C}}\mathbb{E}_{m\sim p_{\mathcal{M}}(\cdot \mid c)}[R(\mathcal{G}_{c,m})],
    \label{eq:objective_function}
\end{equation}
where $p_{\mathcal{M}}(\cdot \mid c)$ is an independent pairwise Bernoulli merge policy parameterized by $\mathcal{M}$, and $R$ represents the reward function. We formulate the policy $p_{\mathcal{M}}(m \mid c)$ as:

\begin{equation}
    p_{\mathcal{M}}(m \mid c) = \prod_{(i,j)\in\mathcal{A}(c)}
    \mathcal{M}_{ij}^{m_{ij}}(1-\mathcal{M}_{ij})^{1-m_{ij}},
    \label{eq:merge_policy}
\end{equation}
where $\mathcal{A}(c)$ denotes the set of adjacent role pairs in configuration $c$.
To preserve the node-wise dependencies inherently enforced by the topology, \sys{} strictly restricts merging operations to adjacent nodes within a given configuration $c$.
Furthermore, to obtain $\mathcal{G}_{c,m}$, \sys{} merges each connected component of the pairs with $m_{ij} = 1$ into a single composite role.
For example, if $m_{ij} = m_{hj} = 1$, the roles $r_h$, $r_i$, and $r_j$ are merged together.

To achieve both accuracy maximization and token cost minimization, we design the reward function $R$ in the following general form:
\begin{equation}
    R(\mathcal{G}_{c,m}) \approx \text{Acc}(\mathcal{G}_{c,m}) + \Delta\text{Tok}(\mathcal{G}_{c,m}),
    \label{eq:reward_approx}
\end{equation}
where $\text{Acc}(\mathcal{G}_{c,m})$ and $\Delta\text{Tok}(\mathcal{G}_{c,m})$ denote the accuracy and the token reduction ratio of the merged graph $\mathcal{G}_{c,m}$ relative to its unmerged counterpart, respectively (detailed in Sec.~\ref{subsec:offline}).

\subsection{Merge Initialization}
\label{subsec:init}

\paragraph{Merge probability.}
\sys{} initializes the merge probability $\mathcal{M}_{ij}^{init}$ between the $i$-th and $j$-th roles as:

\begin{equation}
    \mathcal{M}_{ij}^{init} = \lambda \cdot \max(\text{sim}(P_{i}, P_{j}), 0) + (1 - \lambda) \cdot \text{LLM}(P_{i}, P_{j}),
    \label{eq:merge_init}
\end{equation}
where $P_{i}$ and $P_{j}$ denote the system prompts of the $i$-th and $j$-th roles, respectively, and $\lambda$ is a controllable parameter that balances the two terms.
Here, $\text{sim}(\cdot,\cdot)$ is the cosine similarity between system prompt embeddings, and $\text{LLM}(\cdot,\cdot)$ is an LLM-based scorer that rates how semantically related the two given prompts are on a scale from 0 to 1.
Since both terms lie in $[0,1]$, the resulting $\mathcal{M}_{ij}^{init}$ is bounded within $[0,1]$.
The prompt used for this assessment is provided in Sec. B of the supplementary material.

\paragraph{Prompt synthesis.}
Before learning the merge probabilities, \sys{} prepares a merged prompt for every candidate group of roles to be merged.
Since the topology is not fixed during learning, any subset of roles may become adjacent and thus mergeable.
\sys{} therefore prepares merged prompts for all $2^n - n - 1$ subsets of two or more roles.
Each merged prompt is synthesized by an LLM using the prompt in Sec. B of the supplementary material.

\subsection{Role-level Mergeability Learning}
\label{subsec:offline}

The goal of \sys{} is to find the merge probability matrix $\mathcal{M}$ that satisfies Eq.~\eqref{eq:objective_function}.
However, since $\text{Acc}(\mathcal{G}_{c,m})$ and $\Delta \text{Tok}(\mathcal{G}_{c,m})$ are non-differentiable, we adopt a policy-gradient approach~\cite{williams1992simple}.
To satisfy the constraint $\mathcal{M}_{ij} \in [0,1]$ and to avoid gradient explosion near the probability boundaries, we parameterize each merge probability $\mathcal{M}_{ij}$ with an unconstrained logit $\theta_{ij} \in \mathbb{R}$~\cite{williams1992simple}.

\begin{equation}
    \mathcal{M}_{ij} = \sigma(\theta_{ij}) = \frac{1}{1+e^{-\theta_{ij}}},
\end{equation}
where $\sigma(\cdot)$ is the sigmoid function and $\theta$ is initialized from $\mathcal{M}^{init}$ via $\theta_{ij} = \sigma^{-1}(\mathcal{M}_{ij}^{init})$ after clipping $\mathcal{M}_{ij}^{init}$ to $[0.01, 0.99]$.

The policy gradient is estimated as

\begin{align}
    \nabla_{\theta}\mathbb{E}_{c\sim \mathcal{C}}\mathbb{E}_{m\sim p_{\mathcal{M}}(\cdot\mid c)}[R(\mathcal{G}_{c,m})]
    &\approx \frac{1}{\mathcal{K}}\sum^{\mathcal{K}}_{k=1} (R(\mathcal{G}_{c^{k},m^{k}}) - b_{t-1}) \nonumber \\
    &\quad \cdot \nabla_{\theta}\log p_{\mathcal{M}}(m^{k}\mid c^{k}),
\end{align}
where $\mathcal{K}$ is the number of sampled rollouts and $k$ is their index.
Each rollout samples a configuration $c^{k}\sim \mathcal{C}$ and a merge mask $m^{k}\sim p_{\mathcal{M}}(\cdot\mid c^{k})$.
Under the sigmoid parameterization, the log-derivative reduces to the closed form $m_{ij}-\sigma(\theta_{ij})$ for each pair $(i,j)$, and the gradient is nonzero only for pairs in $\mathcal{A}(c^{k})$ (a detailed derivation is provided in Sec. C of the supplementary material).

To reduce the variance of the gradient estimator, at the $t$-th batch we use an exponential moving average (EMA) of the reward from the $(t-1)$-th batch as the baseline $b_{t-1}$~\cite{mnih2014neural}:
\begin{equation}
    b_{t-1} = \eta\cdot b_{t-2} + (1 - \eta) \cdot \frac{1}{\mathcal{K}} \sum^{\mathcal{K}}_{k=1}R^{(t-1)}(\mathcal{G}_{c^k,m^k}),
\end{equation}
where $\eta$ is a controllable parameter and $b_{0}=0$.

During training, each sampled graph $\mathcal{G}_{c^k,m^k}$ falls into one of the following five cases:
\begin{enumerate}[label=C\arabic*., leftmargin=*, topsep=2pt]
    \item[C1.] The merged graph produces a correct answer, and the unmerged graph is also correct.
    \item[C2.] The merged graph produces a correct answer, while the unmerged graph is incorrect.
    \item[C3.] The merged graph produces an incorrect answer, while the unmerged graph is correct.
    \item[C4.] The merged graph produces an incorrect answer, and the unmerged graph is also incorrect.
    \item[C5.] No roles are merged.
\end{enumerate}

For C1, where the merged graph produces a correct answer, \sys{} grants a reward of $\alpha + \beta \cdot \Delta \text{Tok}$, reflecting both the correct answer and the token savings.
For C2, where merging turns an incorrect answer into a correct one, \sys{} rewards more strongly with $2\alpha + \beta \cdot \Delta \text{Tok}$.
In contrast, C3 is penalized by $-\gamma$ regardless of any token savings, since merging degrades accuracy by turning a correct answer into an incorrect one.
For C4, although the merged graph fails to produce a correct answer, so does the unmerged graph; \sys{} therefore rewards it by $\beta \cdot \Delta \text{Tok}$ for reducing token usage.
Finally, for C5, no merging occurs, so there is no merged graph to evaluate against its unmerged counterpart.
\sys{} thus assigns no reward.
Each case instantiates Eq.~\eqref{eq:reward_approx}, where $\alpha$ and $\gamma$ realize the accuracy term and $\beta \cdot \Delta \text{Tok}$ realizes the token term, and the reward is defined as follows:
\begin{equation}
    R(\mathcal{G}_{c,m}) = \begin{cases}
        \alpha + \beta \cdot \Delta \text{Tok} & \text{if C1,} \\
        2\alpha + \beta \cdot \Delta \text{Tok} & \text{if C2,} \\
        -\gamma & \text{if C3,} \\
        \beta \cdot \Delta \text{Tok} & \text{if C4,} \\
        0 & \text{if C5.}
        \end{cases}
        \label{eq:reward}
\end{equation}

$\Delta \text{Tok}$ denotes the token reduction ratio achieved by merging roles, computed as:
\begin{equation}
    \Delta \text{Tok} = 1 - \frac{L_{\mathcal{G}_{\mathrm{mer}}}}{L_{\mathcal{G}_{\mathrm{unmer}}}},
\end{equation}
where $L_{\mathcal{G}_{\mathrm{mer}}}$ and $L_{\mathcal{G}_{\mathrm{unmer}}}$ denote the token counts of the merged and unmerged graphs, respectively.
Note that $\Delta \text{Tok}$ becomes negative when merging increases the token count, so \sys{} is naturally penalized for merges that do not reduce token usage.

\begin{figure}
    \centering
    \includegraphics[width=1\linewidth]{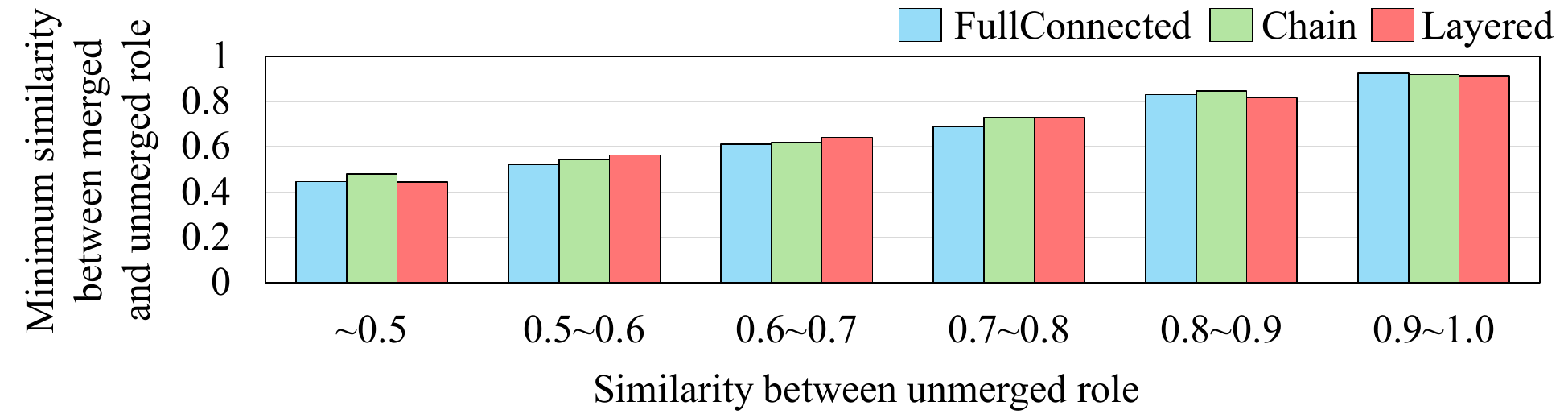}
    \caption{Output similarity of two roles versus their merged role, across three topologies.}
    \label{fig:cossim}
\end{figure}

\begin{table*}[t]
    \centering
    \small
    \setlength{\tabcolsep}{4pt}
    \renewcommand{\arraystretch}{1.1}
    \begin{tabularx}{\textwidth}{l|>{\centering\arraybackslash}X|>{\centering\arraybackslash}X>{\centering\arraybackslash}X>{\centering\arraybackslash}X>{\centering\arraybackslash}X>{\centering\arraybackslash}X>{\centering\arraybackslash}X|>{\centering\arraybackslash}X}
        \hline
        \textbf{Method} & \textbf{Paradigm} & \textbf{MMLU} & \textbf{SVAMP} & \textbf{GSM8K} & \textbf{AQuA} & \textbf{HumanEval} & \textbf{MBPP} & \textbf{Avg.} \\
        \hline
        \multicolumn{9}{c}{Base model: Deepseek-V3 (671B)} \\
        \hline
        Vanilla          & single  &      84.97\% &      93.67\% &      94.68\% &      84.58\% &      88.43\% &      75.66\% &      87.00\% \\
        CoT              & single  &      84.31\% &      93.94\% &      95.15\% &      85.42\% &      89.26\% &      74.49\% &      87.09\% \\
        AgentPrune       & prune   &      89.32\% &      94.67\% & \underline{95.65\%} & \underline{89.76\%} & 91.74\% & 84.95\% & 91.02\% \\
        AgentDropout     & prune   &      88.67\% &      95.11\% &      95.58\% &      88.71\% &      92.29\% &      83.38\% &      90.62\% \\
        SafeSieve        & prune   & \underline{90.41\%} & \textbf{95.67\%} & 94.41\% & \underline{89.76\%} & \underline{93.11\%} & \textbf{86.41\%} & \underline{91.63\%} \\
        \sys{}           & merge   & \textbf{91.50\%} & \underline{95.44\%} & \textbf{96.23\%} & \textbf{89.90\%} & \textbf{93.66\%} & \underline{85.63\%} & \textbf{92.06\%} \\
        \hline
        \multicolumn{9}{c}{Base model: GPT-4o-mini} \\
        \hline
        Vanilla          & single  &      80.39\% &     91.00\% &       88.20\% &      78.61\% &      88.15\% &      70.97\% &      82.89\% \\
        CoT              & single  &      81.48\% &     89.44\% &       89.01\% &      80.84\% &      90.36\% &      70.67\% &      83.63\% \\
        AgentPrune       & prune   &      80.61\% & \underline{92.56\%} & \textbf{93.66\%} & 81.76\% & 90.08\% &     73.41\% &      85.35\% \\
        AgentDropout     & prune   &      81.48\% &     91.56\% &       93.38\% & \underline{83.73\%} & \underline{91.18\%} & 73.80\% & 85.86\% \\
        SafeSieve        & prune   & \underline{82.79\%} & 91.89\% &    92.72\% &      82.02\% & \underline{91.18\%} & \textbf{77.91\%} & \underline{86.42\%} \\
        \sys{}           & merge   & \textbf{83.66\%} & \textbf{92.78\%} & \underline{93.40\%} & \textbf{84.25\%} & \textbf{91.74\%} & \underline{76.74\%} & \textbf{87.09\%} \\
        \hline
        \multicolumn{9}{c}{Base model: Qwen2.5 (32B)} \\
        \hline
        Vanilla          & single  &      82.35\% &    86.89\% &       90.85\% &      82.68\% &      86.50\% &       74.68\% &      83.99\% \\
        CoT              & single  &      82.57\% &    87.22\% &       89.46\% &      82.02\% &      88.15\% &       75.37\% &      84.13\% \\
        AgentPrune       & prune   &      84.10\% &    93.00\% & \underline{93.56\%} & \textbf{85.43\%} & 88.15\% &  75.66\% &      86.65\% \\
        AgentDropout     & prune   &      84.10\% & \underline{93.33\%} & 86.96\% &   85.04\% & \underline{88.98\%} & 77.32\% &    85.96\% \\
        SafeSieve        & prune   & \underline{84.53\%} & 92.78\% &   92.06\% & \underline{85.30\%} & \underline{88.98\%} & \underline{82.80\%} & \underline{87.74\%} \\
        \sys{}           & merge   & \textbf{86.06\%} & \textbf{93.56\%} & \textbf{94.47\%} & \textbf{85.43\%} & \textbf{89.26\%} & \textbf{83.58\%} & \textbf{88.72\%} \\
        \hline
    \end{tabularx}
    \caption{Accuracy comparison between \sys{} and baselines. Results for Vanilla and CoT on Deepseek-V3 are taken from AgentDropout, except for MBPP. \textbf{Bold} and \underline{underline} denote the best and runner-up results, respectively.}
    \label{tab:main_acc}
\end{table*}

\begin{table*}[t]
    \centering
    \small
    \setlength{\tabcolsep}{4pt}
    \renewcommand{\arraystretch}{1.1}
    \begin{tabularx}{\textwidth}{l|>{\centering\arraybackslash}X|>{\centering\arraybackslash}X>{\centering\arraybackslash}X>{\centering\arraybackslash}X>{\centering\arraybackslash}X>{\centering\arraybackslash}X>{\centering\arraybackslash}X|>{\centering\arraybackslash}X}
        \hline
        \textbf{Method} & \textbf{Paradigm} & \textbf{MMLU} & \textbf{SVAMP} & \textbf{GSM8K} & \textbf{AQuA} & \textbf{HumanEval} & \textbf{MBPP} & \textbf{Avg.} \\
        \hline
        Vanilla          & single  &        138K&          54K&      370K&       109K&       119K&      238K&     171K \\
        CoT              & single  &        194K&          79K&      437K&       132K&       120K&      246K&     201K \\
        AgentPrune       & prune   &      1,065K&       1,890K&    7,284K&     1,402K&       438K&      886K&   2,161K \\
        AgentDropout     & prune   &      1,217K&       1,368K&    5,945K&     1,051K&       336K&      843K&   1,793K \\
        SafeSieve        & prune   &      1,209K&         626K&    7,258K&     1,406K&       266K&      575K&   1,890K \\
        \sys{}           & merge   &        473K&         636K&    3,316K&       885K&       124K&      260K&     949K \\
        \hline
    \end{tabularx}
    \caption{Token usage comparison between \sys{} and baselines under the Deepseek-V3 (671B) setting.}
    \label{tab:main_token}
\end{table*}

\subsection{Node-level Merge Refinement}
\label{subsec:online}

Based on the merge probability matrix $\mathcal{M}$ optimized through role-level mergeability learning, \sys{} selects the top-$K_{\text{off}}$ node pairs with the highest merge probabilities.
At runtime, as during training, \sys{} performs merging only on adjacent agent nodes.
For merge stability, when \sys{} merges several roles into one, it skips the merge if any combination of roles within the merged group has a merge probability below $Th_{m}$.
In addition, when ties in merge probability yield more than $K_{\text{off}}$ candidate pairs, \sys{} merges them in the execution order of the agents in the MAS.

While role-level mergeability learning identifies topology-agnostic role pairs that are effective to merge, \sys{} further merges role pairs at runtime by accounting for the given topology, so as to reduce token usage even further.
However, unlike training, ground-truth labels are unavailable at runtime, so the accuracy and token differences between the merged and unmerged graphs cannot be compared, and thus Eq.~\eqref{eq:reward} cannot be computed.
To address this, \sys{} leverages the output similarity of each agent node.

Fig.~\ref{fig:cossim} shows, for a four-role MAS evaluated on 100 HumanEval samples with Qwen2.5 (32B), the relationship between the output similarity of individual roles and the similarity of the merged role.
The horizontal axis denotes the cosine similarity between the outputs of two agents with distinct roles $r_i$ and $r_j$, and the vertical axis denotes the lower of the two similarities between the merged role $r_{ij}$ and the original roles $r_i$ and $r_j$, which conservatively captures how well both original roles are preserved.
Across three topologies (`FullConnected', `Chain', and `Layered'), we observe that, regardless of topology, a higher similarity between the individual outputs of two distinct roles corresponds to a higher similarity of the merged role, indicating that the merged role preserves the outputs of the original roles. Further analysis across LLMs, benchmarks, and role pool sizes is provided in Sec. F of the supplementary material.

Based on this observation, \sys{} uses similarity as a proxy signal for accuracy, additionally merging agent nodes with high similarity, which are expected to maintain stable outputs after merging, thereby further reducing token usage.
To this end, given nodes $u$ and $v$ in a MAS with roles $r(u)$ and $r(v)$, \sys{} computes a runtime score $\mathcal{S}_{uv}^{B}$ as:
\begin{equation}
\begin{split}
    \mathcal{S}_{uv}^{B} = {}& \delta \cdot \mathcal{M}_{r(u)r(v)} \\
    &+ (1 - \delta) \cdot \frac{1}{|\mathcal{B}_{uv}|}\sum_{b \in \mathcal{B}_{uv}} \max(\text{sim}(O^{b}_{u}, O^{b}_{v}), 0),
\end{split}
\label{eq:online_score}
\end{equation}
where $\delta$ is a controllable parameter, $B$ is the number of inference batches so far, and $\mathcal{B}_{uv}$ is the index set of those batches in which $u$ and $v$ are not merged into the same node.
$O^{b}_{u}$ and $O^{b}_{v}$ are the outputs of nodes $u$ and $v$ at the $b$-th inference batch. To avoid extra executions, \sys{} uses each merged node's output as that of its original nodes.
Based on $\mathcal{S}_{uv}^{B}$, in addition to the top-$K_{\text{off}}$ pairs already merged, \sys{} selects and merges the top-$K_{\text{on}}$ node pairs at runtime.
If $\mathcal{B}_{uv} = \emptyset$, we set $\mathcal{S}^{B}_{uv} = \delta \cdot \mathcal{M}_{r(u)r(v)}$.
As before, for merge stability, \sys{} skips any pair whose merge probability is below $Th_{m}$ and merges only adjacent nodes.

\section{Experiments}
\label{sec:eval}

\begin{table}[t]
    \centering
    \small
    \resizebox{1\columnwidth}{!}{
    \begin{tabular}{l|ccc|c}
        \hline
        \textbf{Method} & \textbf{MMLU} & \textbf{SVAMP} & \textbf{HumanEval} & \textbf{Avg.} \\
        \hline
        \multicolumn{5}{c}{Topology: Chain} \\
        \hline
        AgentPrune       &       84.31\%&       93.67\%&      \underline{90.08\%} &      89.35\%\\
        AgentDropout     &       \textbf{85.62\%} &      \underline{94.00\%} &       88.43\%&       89.35\%\\
        SafeSieve        &       \underline{84.97\%} &       93.00\%&       \textbf{91.74\%}&       \underline{89.90\%} \\
        \sys{}           &       \textbf{85.62\%} &       \textbf{94.67\%}&      \underline{90.08\%} &       \textbf{90.12\%} \\     
        \hline
        \multicolumn{5}{c}{Topology: Layered} \\
        \hline
        AgentPrune       &      83.66\% &      \textbf{94.33\%}&      \underline{89.26\%} &      89.08\% \\
        AgentDropout     &      83.66\% &      92.67\% &      87.60\% &     87.98\% \\
        SafeSieve        &      \textbf{86.93\%} &      \underline{93.33\%} &      \underline{89.26\%} &     \underline{89.84\%} \\
        \sys{}           &      \underline{85.62\%} &      \textbf{94.33\%} &      \textbf{90.91\%} &      \textbf{90.29\%} \\
        \hline
        \multicolumn{5}{c}{Topology: Random} \\
        \hline
        AgentPrune       &      \underline{84.97\%} &      \underline{93.67\%} &     \underline{90.08\%} &     \underline{89.57\%} \\
        AgentDropout     &      83.66\% &      \underline{93.67\%} &      87.60\% &      88.31\% \\
        SafeSieve        &      83.66\%&      92.00\% &      89.26\% &      88.31\% \\
        \sys{}           &      \textbf{87.58\%} &      \textbf{94.67\%} &      \textbf{91.74\%} &      \textbf{91.33\%} \\
        \hline
    \end{tabular}
    }
    \caption{Accuracy comparison between \sys{} and SOTA post-pruning methods across various topologies.}
    \label{tab:top_acc}
\end{table}

\subsection{Experiment Setup}

\paragraph{Models and Benchmarks.}
To demonstrate the efficiency
of \sys{}, we conduct experiments across diverse models and datasets.
For closed-source models, we use GPT-4o-mini~\cite{openai2024gpt4omini}.
For open-source models, we use Deepseek-V3 (671B)~\cite{liu2024deepseek} and Qwen2.5 (32B)~\cite{team2024qwen2}.
Deepseek-V3 (671B) and GPT-4o-mini are served through OpenRouter.
We evaluate general reasoning on MMLU~\cite{hendrycks2020measuring}, mathematical reasoning on GSM8K~\cite{cobbe2021training}, SVAMP~\cite{patel2021nlp}, and AQuA~\cite{ling2017program}, and code generation on HumanEval~\cite{chen2021evaluating} and MBPP~\cite{austin2021program}.

\paragraph{Baselines.}
We compare \sys{} with direct reasoning methods, Vanilla and Chain-of-Thought (CoT)~\cite{wei2022chain}, and with state-of-the-art (SOTA) post-pruning methods, AgentPrune~\cite{zhang2025cut}, AgentDropout~\cite{wang2025agentdropout}, and SafeSieve~\cite{zhang2026safesieve}.
We follow the overall experimental setup of AgentDropout and SafeSieve.
For the MAS configuration, we use a five-role MAS for AQuA and GSM8K and a six-role MAS for the remaining benchmarks, each including a final decision role.
We fix the number of rounds to one.
Both \sys{} and AgentDropout use 40 training samples for learning, and for HumanEval we use the first 40 samples for training and the rest for evaluating all methods.
Unlike post-pruning, \sys{} learns in a topology-agnostic manner and is therefore applicable to any topology.
To demonstrate this, we apply \sys{} to the direct generation methods G-Designer~\cite{zhang2025gdesigner} and ARG-Designer~\cite{li2026assemble}.

\paragraph{Implementation Details.}
We set the temperature of all LLMs to one, and use all-mpnet-base-v2~\cite{reimers2019sentence} as the embedding model for cosine similarity computation.
For training, we set $\alpha=1$, $\beta=1$, $\gamma=5$, $\lambda=0.5$, $\eta=0.9$, with one epoch and a learning rate of 0.3.
We set $\mathcal{K}=6$ for the code generation domain (i.e., HumanEval and MBPP) and $\mathcal{K}=3$ for the others.
For inference, we set $Th_{m}=0.4$ and $\delta=0.8$, and use $K_{\text{off}}=1$ for AQuA and GSM8K, which involve fewer agents, and $K_{\text{off}}=2$ for the others, with $K_{\text{on}}=1$ throughout.

\begin{table}[t]
    \centering
    \small
    \resizebox{1\columnwidth}{!}{
    \begin{tabular}{l|ccc|c}
        \hline
        \textbf{Method} & \textbf{MMLU} & \textbf{SVAMP} & \textbf{HumanEval} & \textbf{Avg.} \\
        \hline
        \multicolumn{5}{c}{Topology: Chain} \\
        \hline
        AgentPrune       &       625K&       1,985K&       346K&       985K  \\
        AgentDropout     &       590K&       1,523K&       295K&       803K  \\
        SafeSieve        &       626K&         746K&       225K&       532K  \\
        \sys{}           &       356K&         602K&       111K&       356K  \\
        \hline
        \multicolumn{5}{c}{Topology: Layered} \\
        \hline
        AgentPrune       &       652K&       1,997K&       356K&       1,002K  \\
        AgentDropout     &       616K&       1,431K&       291K&       779K  \\
        SafeSieve        &       837K&         707K&       233K&         592K  \\
        \sys{}           &       413K&         525K&       101K&         346K  \\
        \hline
        \multicolumn{5}{c}{Topology: Random} \\
        \hline
        AgentPrune       &       774K&       2,051K&       322K&       1,049K  \\
        AgentDropout     &       505K&       1,399K&       304K&       736K  \\
        SafeSieve        &       839K&         710K&       224K&         591K  \\
        \sys{}           &       407K&         470K&       108K&         328K  \\
        \hline
    \end{tabular}
    }
    \caption{Token usage comparison between \sys{} and SOTA post-pruning methods across various topologies.}
    \label{tab:top_token}
\end{table}

\begin{table}[t]
    \centering
    \small
    \resizebox{1\columnwidth}{!}{
    \begin{tabular}{l|ccc|c}
        \hline
        \textbf{Method} & \textbf{MMLU} & \textbf{SVAMP} & \textbf{HumanEval} & \textbf{Avg.} \\
        \hline
        \hline
        G-Designer       &      84.97\% &      \underline{93.00\%} &      86.78\% &     88.25\%  \\
        + Mergeability Learning    &      \underline{85.62\%} &      \textbf{95.00\%} &      \underline{89.26\%} &      \underline{89.96\%} \\
        + Merge Refinement     &      \textbf{86.27\%} &      \underline{93.00\%} &      \textbf{90.91\%} &      \textbf{90.06\%} \\
        \hline
        ARG-Designer        &      \textbf{83.66\%} &      \underline{93.33\%} &      \underline{89.26\%} &      88.75\%  \\
        + Mergeability Learning          &      \textbf{83.66\%} &      \textbf{93.67\%} &      \textbf{90.91\%} &      \textbf{89.41\%}  \\
        \hline
        \hline
        G-Designer                 &       970K &       2,169K &       318K &     1,152K  \\
        + Mergeability Learning    &       552K &       1,950K &       149K &       884K  \\
        + Merge Refinement         &       481K &       1,481K &       122K &       695K  \\
        \hline
        ARG-Designer               &       495K &      1,071K &      213K &       593K  \\
        + Mergeability Learning    &       453K &        683K &       91K &       409K  \\
        \hline
    \end{tabular}
    }
    \caption{Accuracy (upper) and token usage (lower) when applying each component of \sys{} to G-Designer and ARG-Designer.}
    \label{tab:dynamic_acc}
\end{table}

\subsection{Experimental Results}

\paragraph{Accuracy.}
Tab.~\ref{tab:main_acc} reports the accuracy of \sys{} and existing SOTA post-pruning methods across six benchmarks.
All MAS methods are evaluated on the FullConnected topology.
On average, \sys{} achieves higher accuracy than both the SOTA methods and the single agent across all LLMs.
Specifically, on Qwen2.5 (32B), \sys{} achieves an average accuracy of 88.72\%, compared to 87.74\% for SafeSieve.
This suggests that \sys{} avoids merging role pairs that could degrade accuracy, instead identifying and merging pairs that preserve the functionality of each role.

\paragraph{Efficiency.}
Tab.~\ref{tab:main_token} reports the runtime token usage of each method on Deepseek-V3 (671B).
Vanilla and CoT use a single agent and thus incur the lowest token usage, but achieve low accuracy.
In contrast, \sys{} achieves the highest accuracy on average.
For example, on the MMLU benchmark with Deepseek-V3, \sys{} achieves the highest accuracy while using about 55.6\% fewer tokens than the SOTA post-pruning methods.
This shows that, although the merge paradigm reduces the number of agents more aggressively than the existing prune paradigm, it still preserves the functionality of each role.
Detailed results, including standard deviations and token usage for GPT-4o-mini and Qwen2.5 (32B), are provided in Sec. F of the supplementary material.

\paragraph{Generality: Static Topology.}
To verify that \sys{} remains efficient across diverse topologies, we measure accuracy and token usage on the Chain, Layered, and Random topologies using Qwen2.5 (32B).
Importantly, \sys{} requires no additional training when the topology changes.
As shown in Tab.~\ref{tab:top_acc}, \sys{} still achieves higher average accuracy than the SOTA post-pruning methods even as the topology varies.
On the Random topology, AgentPrune attains 89.57\%, whereas \sys{} attains 91.33\%.
At the same time, as shown in Tab.~\ref{tab:top_token}, \sys{} consistently uses the fewest tokens regardless of topology.
This indicates that the role-level mergeability learning of \sys{} identifies effective merging pairs in a topology-agnostic manner, jointly accounting for accuracy and token usage.

\paragraph{Generality: Dynamic Topology.}
Leveraging the applicability of \sys{} to diverse topologies, we apply \sys{} to G-Designer and ARG-Designer using Qwen2.5 (32B).
We add each component, role-level mergeability learning and node-level merge refinement, in turn and compare their performance.
We set $K_{\text{off}}=1$ and $K_{\text{on}}=1$.
Since ARG-Designer changes both agent nodes and edges at runtime, we apply only mergeability learning, without node-level merge refinement.
As shown in Tab.~\ref{tab:dynamic_acc}, applying each component of \sys{} reduces token usage without degrading accuracy relative to G-Designer and ARG-Designer.
This shows that MAS topologies produced by existing direct generation methods still leave room for optimization, and that applying \sys{} further improves their efficiency.

\begin{table}[t]
    \centering
    \small
    \resizebox{1\columnwidth}{!}{
    \begin{tabular}{l|ccc|c}
        \hline
        \textbf{Method} & \textbf{MMLU} & \textbf{SVAMP} & \textbf{HumanEval} & \textbf{Avg.} \\
        \hline
        \hline
        \sys{}                     &      86.06\% &      93.56\% &      89.26\% &     89.62\%   \\
        w/o Prompt synthesis       &      83.88\% &      93.22\% &      88.71\% &      88.60\%  \\
        Random merge (2)           &      84.31\% &      92.89\% &      87.60\% &      88.27\%  \\
        Random merge (3)           &      83.01\% &      92.67\% &      85.95\% &      87.21\%  \\
        w/o Merge refinement       &      85.84\% &      93.89\% &      89.26\% &      89.66\%  \\
        \hline
        \hline
        \sys{}                     &      415K &      469K &      115K &      333K  \\
        w/o Prompt synthesis       &      317K &      475K &      113K &      302K  \\
        Random merge (2)           &      552K &      604K &      106K &      420K  \\
        Random merge (3)           &      363K &     479K &       84K &      309K  \\
        w/o Merge refinement       &      640K &      635K &      117K &      464K  \\
        \hline
    \end{tabular}
    }
    \caption{Accuracy (upper) and token usage (lower) for the ablation study of \sys{}.}
    \label{tab:ablation}
\end{table}

\subsection{Ablation Study}

Tab.~\ref{tab:ablation} reports the accuracy and token usage of \sys{} when each component (prompt synthesis, mergeability learning, and merge refinement) is modified, on the MMLU, SVAMP, and HumanEval benchmarks with Qwen2.5 (32B) under the FullConnected topology.
First, when the two prompts are concatenated instead of synthesized by an LLM in merge initialization, the merged prompt is shorter and thus uses fewer tokens.
However, accuracy drops because the two distinct prompts are not sufficiently integrated and their output formats are not unified.
Second, when merging is performed randomly on two or three agent nodes without role-level mergeability learning, more merged agents lead to lower token usage but also a gradual drop in accuracy.
Finally, without node-level merge refinement, accuracy slightly increases at the cost of higher token consumption, as the average token usage rises substantially from 333K to 464K.
This indicates that node-level merge refinement trades a marginal accuracy gain for a substantial reduction in token usage.
These results show that \sys{} optimizes the MAS topology by leveraging all of its components rather than any single one.

\begin{table}[t]
    \centering
    \small
    \setlength{\tabcolsep}{4pt}
    \resizebox{\columnwidth}{!}{
    \begin{tabular}{l|cc|cc|cc}
        \hline
        \multirow{2}{*}{\textbf{Method}}
        & \multicolumn{2}{c|}{\textbf{MMLU}}
        & \multicolumn{2}{c|}{\textbf{SVAMP}}
        & \multicolumn{2}{c}{\textbf{HumanEval}} \\
        \cline{2-7}
        & \textbf{Acc}  & \textbf{Cost}
        & \textbf{Acc}  & \textbf{Cost}
        & \textbf{Acc} & \textbf{Cost} \\
        \hline

        AgentPrune
        &  88.24\%    & \textcent 34.04
        &  93.33\%    & \textcent 60.98
        &  91.74\%    & \textcent 17.64 \\

        AgentDropout
        & 87.58\%             & \textcent 36.13
        & \textbf{95.33\%}    & \textcent 46.26
        & 88.43\%             & \textcent 10.39 \\

        SafeSieve
        & \underline{88.89\%}  & \textcent 41.12
        & \underline{95.00\%}  & \textcent 27.04 
        & \textbf{93.39\%}     & \textcent 9.96 \\

        \sys{}
        &  \textbf{90.20\%}    & \textcent 23.96
        &  \textbf{95.33\%}    & \textcent 25.79
        &  \underline{92.56\%} & \textcent 2.59 \\

        \hline
    \end{tabular}
    }
    \caption{Comparison of accuracy and cost between \sys{} and SOTA post-pruning methods under the heterogeneous LLM setting.}
    \label{tab:hetero}
\end{table}

\subsection{Heterogeneous LLM Scenario}
To verify that \sys{} remains efficient in a heterogeneous scenario, where different LLMs, rather than a single LLM, take on different roles, we measure performance and cost on the MMLU, SVAMP, and HumanEval benchmarks using Deepseek-V3 (671B), Llama3.3 (70B)~\cite{grattafiori2024llama}, Gemma3 (27B)~\cite{team2025gemma}, GPT-4o-mini, and Qwen2.5 (7B)~\cite{team2024qwen2}.
For all methods, the final decision role is assigned to Deepseek-V3 (671B).
When merging occurs, \sys{} always merges into the LLM with the larger capacity, so that the merged role is handled by a model capable of covering multiple roles.
Tab.~\ref{tab:hetero} reports the accuracy and cost of each method.
Across all benchmarks, \sys{} incurs the lowest cost while achieving accuracy comparable to or higher than that of the SOTA post-pruning methods.
Detailed per-LLM token usage and cost are provided in Sec. F of the supplementary material.

\section{Conclusion}
\label{sec:conclusion}

Motivated by the observation that merging can substantially reduce the number of tokens in a MAS while preserving the functionality of each agent, we propose \sys{}, a new method for LLM-based MAS.
Through role-level mergeability learning, \sys{} learns topology-agnostic role pairs that improve accuracy while reducing token usage; through node-level merge refinement, it merges nodes with similar outputs for a given topology, further reducing token usage.
Extensive experiments show that \sys{} satisfies all three requirements—accuracy, efficiency, and generality—while outperforming existing methods.


%


{\small
\bibliography{aaai2027}
}


\end{document}